\pdfoutput=1
\documentclass[11pt]{article}
\usepackage[final]{acl}
\usepackage{times}
\usepackage{latexsym}
\usepackage[T1]{fontenc}
\usepackage[utf8]{inputenc}
\usepackage{microtype}
\usepackage{inconsolata}
\usepackage{graphicx}
\usepackage{amsmath,amssymb}
\usepackage{booktabs,multirow}
\usepackage{xcolor}
\usepackage{tikz}
\usetikzlibrary{arrows.meta,positioning,fit,backgrounds}
\definecolor{bridgeblue}{HTML}{215D91}
\definecolor{bridgeorange}{HTML}{BA651D}
\definecolor{bridgegreen}{HTML}{35745A}
\newcommand{\method}{DraftBridge}
\newsavebox{\fitbox}
\newcommand{\fittable}[1]{\sbox{\fitbox}{#1}\ifdim\wd\fitbox>\linewidth\resizebox{\linewidth}{!}{\usebox{\fitbox}}\else\usebox{\fitbox}\fi}
\title{DraftBridge: Bridging Neural Drafts and Context Reuse\\for Speculative Decoding}
\author{%
Steven Lee$^{1}$\thanks{These authors contributed equally to this work.}\quad
Xudong Yang$^{1}$\footnotemark[1]\quad
Yurun Miao$^{1}$\footnotemark[1]\quad
Gang Kou$^{2}$\quad
Jiang Zhu$^{1}$\thanks{Corresponding author: \texttt{zhujiang@do-sh.com}.}\\
$^{1}$Shuihua Future (Sichuan) Technology Co., Ltd., China\\
$^{2}$School of Business Administration, Southwestern University of Finance and Economics, China\\
{\small\texttt{stevenllee@163.com}\quad\texttt{swithunyang918@gmail.com}\quad\texttt{yurunmy@gmail.com}\quad\texttt{kou.gang@qq.com}}}
\begin{document}
\maketitle
\begin{abstract}
Speculative decoding reduces large language model (LLM) inference latency by drafting tokens that a target model verifies in parallel. In code editing, program repair, and multi-turn dialogue, outputs often copy long passages from the request's context, but a few newly generated tokens can break the prefix match that retrieval-based drafting needs. We introduce DraftBridge, a drafter-agnostic retrieval extension that attaches to an existing neural drafter (the host). DraftBridge uses prefixes of the host's draft as exact-match queries into the prompt and committed output, merges the retrieved continuations with the host's candidates into one shared-prefix tree under a common verification budget, and skips the host draft when a retrieved continuation is available and the host's measured drafting cost is high. One fixed rule serves every host. We attach DraftBridge to five hosts from four drafter families (independent draft model, EAGLE-3, SWIFT, DFlash, and CaDDTree) on two 8B targets. On CanItEdit and HumanEvalFix, it speeds up all 20 host--model--dataset settings by 1.05--3.83$\times$ over the unmodified host, reaching 8.73$\times$ over autoregressive decoding on Llama-3.1-8B. On the general-purpose Spec-Bench suite, \method{} accelerates seven of ten host--model settings by up to 1.15$\times$ (and up to 1.17$\times$ on multi-turn and input-grounded subtasks) while preserving baseline throughput on the remaining block-diffusion hosts. With EAGLE-3, DFlash, and CaDDTree, the augmented host is faster than all five retrieval methods we run standalone.

\end{abstract}
\section{Introduction}
\label{sec:introduction}
\begin{figure*}[t]
\centering
\includegraphics[width=\textwidth]{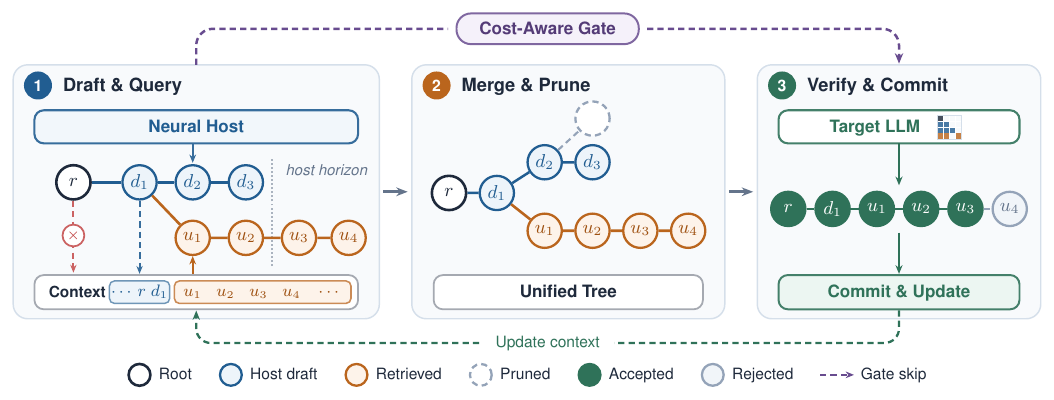}
\caption{One \method{} round on an arbitrary host. (1) Prefixes of the host's draft serve as exact queries into the prompt and the output so far; here the prefix ending in $d_1$ finds a continuation $u_1\text{--}u_4$ extending past the host horizon. (2) Retrieved and drafted paths merge into one tree, keeping the nodes most likely to be accepted. (3) The target verifies the tree in one forward pass, and the accepted tokens also extend the retrieval source. When the root already matches and drafting is slow on this host, the gate skips the draft.}
\label{fig:overview}
\end{figure*}

Large language model outputs often interleave new text with passages already in context: earlier drafts in iterative refinement, retrieved documents, conversation history, and source files in code editing \citep{cassano2024canitedit,madaan2023selfrefine,lewis2020rag}. Connecting neural predictions with such reusable text can accelerate generation.

Speculative decoding reduces sequential generation latency by proposing tokens that a target model verifies in parallel \citep{leviathan2023speculative,chen2023sampling}. Neural drafters now come in several families: an independent small draft model, feature-level heads such as EAGLE-3 \citep{li2025eaglethree}, self-speculative layer skipping such as SWIFT \citep{xia2025swift}, and block diffusion drafters such as DFlash \citep{chen2026dflash}, whose per-position distributions also feed cost-aware draft trees such as CaDDTree \citep{zhang2026caddtree}. Retrieval-based methods instead draft from text: prompt lookup \citep{saxena2023prompt}, suffix structures \citep{oliaro2025suffix,hu2024samdecoding}, adjacency tables of earlier candidates \citep{luo2025tokenrecycling}, and n-gram automata \citep{zhang2026racer}.

The two kinds of proposals have complementary limits. A neural drafter predicts a short horizon at a cost per draft step. Retrieval can propose a long continuation at almost no cost, but only when the current decoding prefix matches an entry point in the context; a few newly generated tokens can hide a much longer reusable continuation from the query. Existing hybrids extend retrieval queries with draft tokens or graft retrieved paths onto a draft tree, but each is built around one drafter \citep{quan2025rasd,shen2026graft}.

Our key insight is that \emph{a short neural draft can unlock a much longer contextual continuation, whatever drafter produced it}. We introduce \method{}, a retrieval extension that attaches to an existing neural drafter, the \emph{host}, without changing it (Figure~\ref{fig:overview}). Prefixes of the host's draft extend exact queries into the prompt and committed output. Each retrieved continuation attaches to the prefix that located it, forming a path that can extend beyond the host's prediction horizon. Retrieved and neural paths merge into one shared-prefix tree, and a best-first allocation selects nodes by estimated acceptance mass under a common verification budget. When the root already matches and drafting is expensive on the host, \method{} sends the retrieved continuation alone. This decision uses drafting and verification times measured during decoding, so one fixed rule, selected on development data, serves every host.

We attach \method{} to five hosts from four drafter families on Llama-3.1-8B-Instruct and Qwen3-8B. On the code-reuse workloads CanItEdit and HumanEvalFix, \method{} is faster than the unmodified host in all 20 host--model--dataset settings, by 1.052--3.831$\times$ (Figure~\ref{fig:hosts}; Table~\ref{tab:main}). The augmented hosts reach up to 8.734$\times$ over autoregressive (AR) decoding on Llama. On the general-purpose Spec-Bench suite, \method{} accelerates seven of ten settings by up to 1.15$\times$ overall (and up to 1.17$\times$ on multi-turn and input-grounded subtasks) while preserving baseline throughput on strong block drafters---whereas prompt-lookup controls degrade those same drafters by 26--32\%. Against two controls that keep the host loop but substitute standard retrieval, PLD-style prompt lookup or SAM-Decoding's suffix automaton, \method{} is faster in 17 and 20 of the 20 code settings, respectively. Against five retrieval methods run standalone on the same requests, EAGLE-3, DFlash, and CaDDTree with \method{} are faster in all six model--dataset settings. Our analysis and component ablations explain these gains: online timing ratios separate fast and slow drafters across a 24$\times$ cost span; draft-conditioned queries reach 2.0--2.4$\times$ as many reusable positions on general text and extend accepted code drafts beyond fixed block horizons; and CPU-side indexing and merging add under 1\% overhead.

\section{Related Work}
\label{sec:related}
\paragraph{Neural proposals and verification cost.}
Speculative decoding separates candidate generation from target-model verification \citep{leviathan2023speculative,chen2023sampling}. Medusa predicts future tokens with additional decoding heads \citep{cai2024medusa}. EAGLE uses target features for drafting, while EAGLE-3 combines multi-layer features with direct token prediction \citep{li2024eagle,li2025eaglethree}. SWIFT drafts with the target itself by skipping a subset of its layers \citep{xia2025swift}. SpecInfer organizes proposals as a tree for parallel verification \citep{miao2024specinfer}. DFlash makes block drafting parallel through diffusion \citep{chen2026dflash}, and DDTree constructs trees from its per-position distributions \citep{ringel2026ddtree}. Sequoia adapts tree structure to hardware cost \citep{chen2024sequoia}; CaDDTree jointly selects diffusion-tree structure and budget through a throughput objective \citep{zhang2026caddtree}. TAPS and PRESTO address the mismatch between diffusion marginals and prefix-conditioned verification \citep{wang2026presto,wang2026taps}. \method{} treats any of these drafters as a host: it uses the host's draft as a source of retrieval queries and as one of two experts when scoring merged paths.

\paragraph{Retrieval and model-free proposals.}
Retrieval offers proposals that need no neural drafter. Prompt lookup decoding (PLD) copies the continuation of the latest n-gram match in the prompt \citep{saxena2023prompt}. REST retrieves draft tokens from a datastore \citep{he2024rest}. SuffixDecoding builds proposals from suffix trees over prompts and previous outputs \citep{oliaro2025suffix}, and SAM-Decoding from suffix automata over the context and a static corpus \citep{hu2024samdecoding}. Token Recycling reuses earlier candidate tokens through an adjacency matrix \citep{luo2025tokenrecycling}, and RACER drafts token trees from an automaton of n-grams observed in the context \citep{zhang2026racer}. These methods depend on an exact entry point at the current prefix. Hybrid methods combine retrieval with neural prediction: RASD extends unsuccessful prompt-lookup queries with draft tokens and fuses retrieved and neural proposal trees \citep{quan2025rasd}, and Graft uses retrieval to supplement a pruned tree and also examines DFlash-style drafting \citep{shen2026graft}. \method{} is not tied to one drafter: the same queries, merge, and fixed rule apply to chains and trees from five hosts of four drafter families.

\paragraph{Context reuse.}
Known context enters generation through retrieved documents \citep{lewis2020rag}, earlier drafts \citep{madaan2023selfrefine}, and tool observations \citep{yao2023react}; serving systems reuse its computation through shared KV caches \citep{kwon2023vllm,zheng2024sglang}. \method{} instead uses this text to propose output tokens.

\section{DraftBridge}
\label{sec:method}
\method{} adds context retrieval to an existing speculative decoder, the \emph{host}, which keeps its drafter, verification budget, and verification kernel. In each round, \method{} issues exact queries at prefixes of the host's draft, merges the retrieved continuations with the draft into one tree, and passes that tree to the host's verifier; before drafting, a cost-aware gate can replace the draft with a retrieved continuation. Table~\ref{tab:method-settings} lists all settings.

\subsection{Background}
\label{sec:background}
Speculative decoding lets a cheap proposer draft candidate tokens that the target verifies in one forward pass \citep{leviathan2023speculative,chen2023sampling}. A draft can be a chain or a tree; tree drafts verify several alternatives at once with attention restricted to each node's ancestors \citep{miao2024specinfer}. Under greedy decoding, verification accepts the longest root-to-node path whose every token equals the target's argmax given its prefix, so the output equals that of autoregressive (AR) decoding. The speedup is governed by $\tau$, the number of tokens committed per verification forward, against the cost of drafting and of verifying a larger tree.

\subsection{Host Interface and Source}
\label{sec:state}
Let $C_t$ be the confirmed prefix in the target KV cache and $r_t$ the pending root, the target's argmax after $C_t$, which is selected but not yet committed. Given $(C_t,r_t)$, the host returns a draft tree $\mathcal T_t$ rooted at $r_t$ together with a cumulative log-probability $\sigma(v)$ for every node, with $\sigma(r_t)=0$. A chain is a tree with one child per node, so chain drafters (an independent draft model or a DFlash block) and tree drafters (EAGLE-3, SWIFT, or CaDDTree) expose the same interface. This is the only requirement \method{} places on the host.

The retrieval source $S_t$ is the prompt followed by the output committed so far in the current request; it is reset for every request and extended at every commit. An exact index over $S_t$ returns up to eight positions where a query occurs.

\subsection{Draft-Conditioned Queries}
\label{sec:bridges}
Let $a_0=(r_t)$, and let $a_{b+1}$ extend $a_b$ with its highest-scoring child in $\mathcal T_t$. For each anchor $a_b$ along this path, \method{} forms the query context $S_t\mathbin\Vert a_b$ and tries its last $w$ tokens for $w\in W=(8,6,4)$ in decreasing order, keeping the first width with at least one occurrence. Each occurrence contributes the continuation $u$ that follows it in $S_t$, truncated to at most $\lambda$ tokens and to the remaining output allowance, and yields the retrieved path $a_b\mathbin\Vert u$.

At $b=0$ the query ends at the target-selected root, as in prompt lookup. At $b>0$ it is the $w$-token suffix ending at the host's $b$th predicted token. A correct draft prefix can thus expose reusable text that a query ending at the root cannot yet reach. All anchors come from the draft already computed in this round, so no additional drafter forward is needed.

The default continuation cap is $\lambda{=}39$ for code-reuse workloads, where accepted copies are long, and $\lambda{=}5$ for general generation, where reusable spans are shorter (Section~\ref{sec:setup}).

\subsection{Shared-Prefix Merge and Allocation}
\label{sec:allocation}
The neural and retrieved paths are inserted into one trie $\mathcal U_t$; identical parent--token edges merge. Two experts score each edge $a\to v$. The host's conditional is
\begin{equation}
\nu(v\mid a)=\frac{e^{\sigma(v)-\sigma(a)}}{\max\bigl(1,\sum_{v'\in\mathrm{ch}_{\mathcal T}(a)}e^{\sigma(v')-\sigma(a)}\bigr)},
\end{equation}
which is zero for an edge outside $\mathcal T_t$. The source conditional $c(v\mid a)$ is the fraction of retrieved occurrences through $a$ that continue with $v$. Their combination
\begin{equation}
q(v\mid a)=\frac{\nu(v\mid a)+c(v\mid a)}{E(a)}
\label{eq:mixture}
\end{equation}
averages over the $E(a)\in\{1,2\}$ experts that have any support at $a$. The prefix mass is $M(v)=M(a)\,q(v\mid a)$ with $M(r_t)=1$. Because $q\le 1$, mass does not increase along a path, so taking nodes in decreasing $M$ yields an ancestor-closed tree. Intuitively, $M(v)$ approximates the probability that the target accepts the path to $v$, so selecting the nodes of largest mass approximately maximizes the expected number of accepted tokens for a given tree size, as in the tree scoring of SuffixDecoding \citep{oliaro2025suffix}. Averaging the experts lets either one vouch for an edge: a long retrieved continuation that the host does not predict keeps half of its source support, and the host's alternatives keep half of theirs where retrieval disagrees.

\method{} selects nodes best-first by $M$ until the tree has $B$ nodes, including the root, or the next candidate's mass falls below a fixed default pruning floor $\theta$. Analogous to fixed probability cutoffs in suffix-tree drafting \citep{oliaro2025suffix}, we fix the verification budget $B{=}60$ (EAGLE-3's default tree size) and pruning floor $\theta{=}0.05$ globally across all hosts and workloads; hosts with smaller drafts keep their own draft size when no retrieved node is selected. Because target verification latency rises sharply once a draft tree exceeds the memory-bound knee (Section~\ref{sec:analysis}), pruning low-mass tails avoids paying verification cost for unlikely branches. If no retrieved node is selected, the host's draft is verified unchanged.

\subsection{Cost-Aware Gate}
\label{sec:routing}
Drafting costs differ widely between hosts: an independent draft model or a layer-skipping drafter runs one forward per drafted position, while a block drafter needs a single forward for the whole block. Before drafting, \method{} queries the root anchor $a_0$ at widths of at least $g$ tokens. On a match, the candidate is the chain $r_t\mathbin\Vert u^\ast$, where $u^\ast$ is the continuation returned by the most occurrences. The gate tracks median drafting and verification times over the rounds drafted so far in the current request. Drafting time includes any synchronization of the host's state. The gate skips drafting and sends the chain alone if the root query matches, the host has drafted at least $m$ rounds in the request, and the median drafting time is at least $\rho$ times the median verification time. Otherwise, \method{} drafts, queries, and merges as above. Skipping the draft gives up the host's alternatives, so it pays off only when drafting is costly relative to verification.

The cost comparison uses only timings, never a host name or type, so one default setting $(g,\rho,m)=(6,0.5,3)$ paired with the fixed pruning floor $\theta{=}0.05$ serves every host (Appendix~\ref{app:rule}).

\subsection{Verification and Commit}
\label{sec:verify}
The host's verifier checks the selected tree in one target forward with ancestor-only attention. A child is accepted only if it equals the target argmax on the accepted prefix, and the first unmatched argmax becomes the next pending root. Accepted tokens update the KV cache, the host's state, and $S_t$ together. Because every proposal is verified this way, \method{} preserves the greedy output of the target for any host and any retrieved content (Appendix~\ref{app:algorithm}).

\section{Experimental Setup}
\label{sec:setup}
\begin{table*}[t]
\centering
\small
\setlength{\tabcolsep}{5pt}
\renewcommand{\arraystretch}{0.92}
\fittable{%
\begin{tabular}{llrrrrrrrr}
\toprule
& & \multicolumn{4}{c}{Llama-3.1-8B} & \multicolumn{4}{c}{Qwen3-8B} \\
\cmidrule(lr){3-6}\cmidrule(lr){7-10}
& & \multicolumn{2}{c}{CanItEdit} & \multicolumn{2}{c}{HumanEvalFix} & \multicolumn{2}{c}{CanItEdit} & \multicolumn{2}{c}{HumanEvalFix$^\ast$} \\
\cmidrule(lr){3-4}\cmidrule(lr){5-6}\cmidrule(lr){7-8}\cmidrule(lr){9-10}
Drafter & Retrieval & Speedup & $\tau$ & Speedup & $\tau$ & Speedup & $\tau$ & Speedup & $\tau$ \\
\midrule
\multirow{4}{*}{EAGLE-3} & None (native) & 2.36$\times$ & 4.92 & 2.85$\times$ & 5.64 & 2.11$\times$ & 4.08 & 2.50$\times$ & 4.62 \\
 & PLD lookup & 4.69$\times$ & 5.74 & 3.64$\times$ & 4.58 & 4.76$\times$ & 5.65 & 3.01$\times$ & 3.78 \\
 & SAM lookup & 5.60$\times$ & 9.01 & 4.96$\times$ & 8.19 & 5.45$\times$ & 8.33 & 3.77$\times$ & 6.19 \\
 & \method{} & \textbf{6.72$\times$} & 13.92 & \textbf{5.52$\times$} & 10.86 & \textbf{6.21$\times$} & 11.79 & \textbf{3.89$\times$} & 6.83 \\
\midrule
\multirow{4}{*}{SpS} & None (native) & 2.26$\times$ & 8.77 & 1.89$\times$ & 7.26 & 1.38$\times$ & 5.57 & 1.10$\times$ & 4.24 \\
 & PLD lookup & 4.38$\times$ & 6.16 & 2.67$\times$ & 4.51 & 4.23$\times$ & 5.87 & \textbf{1.80$\times$} & 3.34 \\
 & SAM lookup & 4.68$\times$ & 10.92 & 2.87$\times$ & 8.20 & 3.97$\times$ & 9.64 & 1.64$\times$ & 5.25 \\
 & \method{} & \textbf{4.98$\times$} & 17.62 & \textbf{2.96$\times$} & 10.42 & \textbf{4.37$\times$} & 15.24 & 1.69$\times$ & 5.66 \\
\midrule
\multirow{4}{*}{SWIFT} & None (native) & 1.09$\times$ & 2.29 & 1.17$\times$ & 2.51 & 1.05$\times$ & 3.86 & 1.07$\times$ & 3.72 \\
 & PLD lookup & 4.11$\times$ & 5.08 & 2.63$\times$ & 3.37 & \textbf{4.08$\times$} & 5.49 & \textbf{2.12$\times$} & 3.16 \\
 & SAM lookup & 3.76$\times$ & 6.44 & 2.54$\times$ & 4.60 & 3.58$\times$ & 8.26 & 1.90$\times$ & 4.84 \\
 & \method{} & \textbf{4.18$\times$} & 8.52 & \textbf{2.72$\times$} & 5.30 & 3.92$\times$ & 11.51 & 1.95$\times$ & 5.06 \\
\midrule
\multirow{4}{*}{DFlash$^\dagger$} & None (native) & 5.52$\times$ & 7.25 & 4.48$\times$ & 5.70 & 7.95$\times$ & 10.68 & 4.89$\times$ & 6.14 \\
 & PLD lookup & 4.89$\times$ & 5.64 & 3.48$\times$ & 3.94 & 5.45$\times$ & 6.20 & 3.20$\times$ & 3.58 \\
 & SAM lookup & 7.11$\times$ & 9.11 & 5.26$\times$ & 6.54 & 8.57$\times$ & 10.91 & 5.00$\times$ & 6.14 \\
 & \method{} & \textbf{8.43$\times$} & 14.35 & \textbf{5.66$\times$} & 8.24 & \textbf{10.44$\times$} & 18.89 & \textbf{5.15$\times$} & 7.02 \\
\midrule
\multirow{4}{*}{CaDDTree$^\dagger$} & None (native) & 5.74$\times$ & 7.87 & 4.94$\times$ & 6.63 & 8.36$\times$ & 11.68 & 5.67$\times$ & 7.42 \\
 & PLD lookup & 4.99$\times$ & 5.79 & 3.69$\times$ & 4.25 & 5.53$\times$ & 6.37 & 3.50$\times$ & 3.95 \\
 & SAM lookup & 7.39$\times$ & 9.76 & 5.82$\times$ & 7.58 & 8.95$\times$ & 11.56 & 5.79$\times$ & 7.32 \\
 & \method{} & \textbf{8.73$\times$} & 15.69 & \textbf{6.25$\times$} & 9.78 & \textbf{10.86$\times$} & 20.54 & \textbf{5.97$\times$} & 8.57 \\
\bottomrule
\end{tabular}}
\caption{Code-reuse workloads: end-to-end speedup over AR and committed tokens per verification step ($\tau$); bold marks the best speedup within each drafter block. PLD and SAM lookup integrate these methods' retrieval into the host loop; standalone retrieval baselines appear in Table~\ref{tab:modelfree}. $^\dagger$Official block-diffusion backend, timed against its own AR. $^\ast$$\lambda{=}20$ (Appendix~\ref{app:protocol}).}
\label{tab:main}
\end{table*}

\begin{figure*}[t]
\centering
\includegraphics[width=\textwidth]{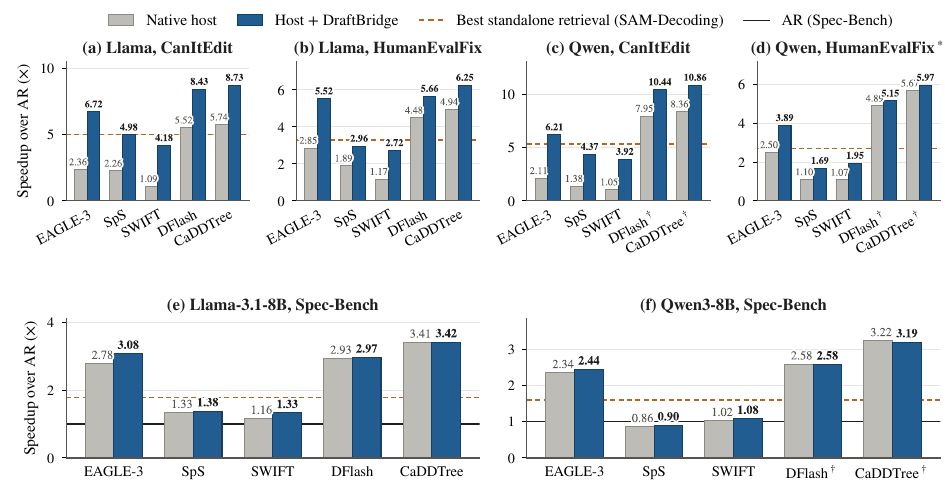}
\caption{End-to-end speedup over AR of each native host and the same host with \method{}. Top: code reuse ($\lambda{=}39$; $^\ast\lambda{=}20$); bottom: Spec-Bench ($\lambda{=}5$). Dashed line: best standalone retrieval baseline (SAM-Decoding in every setting); solid line: AR. Numbers: Tables~\ref{tab:main}, \ref{tab:specbench-cat}, and~\ref{tab:modelfree}. $^\dagger$Official block-diffusion backend (Appendix~\ref{app:protocol}).}
\label{fig:hosts}
\end{figure*}

\paragraph{Models and hosts.}
The targets are Llama-3.1-8B-Instruct and Qwen3-8B (non-thinking mode). We attach \method{} to five hosts from four drafter families. \emph{SpS} uses an independent draft model (Llama-3.2-1B-Instruct or Qwen3-0.6B) with a fixed chain of 9 or 5 tokens, chosen per target for the fastest native host on development data. \emph{EAGLE-3} uses the official Llama head and a public Qwen3-8B head, with 60 nodes and depth 5 \citep{li2025eaglethree}. \emph{SWIFT} skips a fixed set of target layers selected offline on development text \citep{xia2025swift}. \emph{DFlash} uses the released block-diffusion drafters (block length 10 for Llama, 16 for Qwen) \citep{chen2026dflash}. \emph{CaDDTree} uses the official planner on the DFlash distributions, with its cost model profiled on our GPU and at most 60 nodes \citep{zhang2026caddtree}. Each host keeps its own drafter and settings, unchanged between the native host and the host with \method{}.

\paragraph{Workloads.}
The code-reuse workloads are CanItEdit (140 requests from 70 files with descriptive and lazy instructions) \citep{cassano2024canitedit} and the Python HumanEvalFix evaluation split (124 requests) \citep{muennighoff2024octopack}. General generation uses Spec-Bench with all six task groups, 480 questions or conversations, and 560 turns \citep{xia2024specbench}; a later turn sees the method's own earlier answers, which are identical across methods under greedy decoding.

\paragraph{Baselines.}
We compare \method{} against both host-integrated retrieval controls and standalone model-free retrieval methods. For every target, host, and workload, we evaluate autoregressive (AR) decoding, the native host, the host augmented with \method{}, and two retrieval-swap controls that keep the host loop and fall back to the native draft on a miss: \emph{PLD lookup}, which proposes a 10-token prompt-lookup chain on any 1--3-token suffix match \citep{saxena2023prompt}, and \emph{SAM lookup}, which proposes a 16-token (code) or 40-token (Spec-Bench) suffix-automaton chain on matches of at least 5 tokens \citep{hu2024samdecoding}. We also evaluate five standalone training-free retrieval methods---PLD, SuffixDecoding \citep{oliaro2025suffix}, RACER \citep{zhang2026racer}, SAM-Decoding (with Token Recycling fallback), and Token Recycling \citep{luo2025tokenrecycling}---on the same requests under a shared verification backend with method-specific proposal sizes (details in Appendix~\ref{app:baselines}).

\paragraph{Implementation and metrics.}
All experiments run on one NVIDIA A100 80GB GPU in BF16 with batch size 1 and greedy decoding (PyTorch 2.6, CUDA 12.4). Each host runs in its official inference backend with deterministic FP32-accumulated tree-attention kernels, reproducing its backend's AR output token for token on every request. \method{}'s index, queries, and tree merge execute on the CPU with negligible overhead ($<0.3$\,ms/round; Section~\ref{sec:analysis}). We report end-to-end (E2E) speedup---the ratio of summed CUDA-synchronized wall times over all requests, covering prefill, indexing, drafting, retrieval, and verification---and mean committed tokens per verification step ($\tau$; $\tau{=}1$ for AR). Each host is timed against its own backend's AR, while speedups over the native host are measured within the same run. Gate and tree-pruning defaults remain fixed across all hosts and targets ($(g,\rho,m){=}(6,0.5,3)$, budget $B{=}60$, pruning floor $\theta{=}0.05$, widths $W{=}(8,6,4)$), with default continuation caps set by workload type ($\lambda{=}39$ for code reuse, $\lambda{=}5$ for general generation; selection and protocol details in Appendices~\ref{app:rule}--\ref{app:protocol}).

\section{Results}
\label{sec:results}
\subsection{Code-Reuse Workloads}
\method{} speeds up every host on both code-reuse workloads: all 20 host--model--dataset settings are faster than the native host, by 1.052--3.831$\times$ (Figure~\ref{fig:hosts}a--d; Tables~\ref{tab:main} and~\ref{tab:code-rel}), and all 20 paired bootstrap intervals lie above 1 (Table~\ref{tab:ci-tokens}). The relative gain is largest where the native draft is weakest: SWIFT gains 1.813--3.831$\times$ and SpS gains 1.534--3.162$\times$, while the strongest hosts, DFlash and CaDDTree, still gain 1.052--1.528$\times$. These hosts achieve the highest overall throughput: CaDDTree with \method{} reaches 8.734$\times$ over AR on Llama CanItEdit ($\tau$ rising from 7.87 to 15.69) and 6.255$\times$ on Llama HumanEvalFix, and reaches 10.86$\times$ ($\tau{=}20.54$) on Qwen CanItEdit.

Comparing DFlash+\method{} with native CaDDTree reveals an orthogonal advantage in tree construction: CaDDTree branches \emph{within} the fixed diffusion block (10 tokens on Llama, 16 on Qwen) to hedge uncertain positions, whereas \method{} splices continuations \emph{beyond} the block horizon. On three of the four code-reuse settings, DFlash+\method{} surpasses native CaDDTree by 14.5--46.9\% (8.43$\times$ vs.\ 5.74$\times$ on Llama CanItEdit; 10.44$\times$ vs.\ 8.36$\times$ on Qwen CanItEdit), pushing $\tau$ to 14.35 and 18.89---exceeding the diffusion block lengths themselves. Combining both expansions in CaDDTree+\method{} achieves the fastest decoding across every code setting. More broadly, zero-training context reuse bridges architectural gaps between drafter families: on Llama, EAGLE-3+\method{} outperforms both native DFlash and native CaDDTree on CanItEdit and HumanEvalFix by 11.5--22.8\% (and exceeds native DFlash on Spec-Bench, 3.08$\times$ vs.\ 2.93$\times$).

\subsection{General Generation}
\label{sec:specbench}
On Spec-Bench (six task categories, 560 turns; Figure~\ref{fig:hosts}e--f; Tables~\ref{tab:specbench-cat} and~\ref{tab:specbench-rel}), \method{} consistently accelerates hosts where reusable context appears while preserving native throughput on strong block drafters. Across the ten host--model settings, \method{} speeds up seven settings by more than 1\% (with all seven paired bootstrap intervals above 1), delivering up to 1.147$\times$ overall on Llama SWIFT and 1.106$\times$ on Llama EAGLE-3 (3.08$\times$ over AR), with gains reaching 1.171$\times$ on multi-turn conversation and input-grounded subtasks. On the remaining three block-diffusion settings, throughput remains at parity with the native host (0.990--1.002$\times$; per-category breakdown across all 60 cells in Appendix~\ref{app:specbench}).
\subsection{Host-Integrated Retrieval Controls}
\label{sec:controls}
The retrieval-swap controls test whether \method{}'s gains come merely from adding retrieval to the host. On the code-reuse workloads, \method{} reduces wall time by 2.2--17.9\% relative to SAM lookup in all 20 settings and by 1.7--49.1\% relative to PLD lookup in 17 of the 20 settings (Tables~\ref{tab:main} and~\ref{tab:code-rel}). On Spec-Bench, \method{} likewise outperforms SAM lookup in nine of ten settings and reduces wall time by 18.3--31.2\% relative to PLD lookup on EAGLE-3, DFlash, and CaDDTree (Tables~\ref{tab:specbench-cat} and~\ref{tab:specbench-rel}). By contrast, aggressive 1-gram substitution (PLD lookup) severely degrades strong neural drafters across every workload, slowing DFlash and CaDDTree to 0.616--0.887$\times$ of native throughput on code and 0.681--0.744$\times$ on Spec-Bench.

\subsection{Standalone Retrieval Methods}
\label{sec:modelfree}
Among the five standalone retrieval methods (Tables~\ref{tab:modelfree} and~\ref{tab:specbench-cat}; dashed line in Figure~\ref{fig:hosts}), SAM-Decoding is the fastest in all six settings (within 1\% of RACER on Qwen Spec-Bench), reaching 2.705--5.316$\times$ over AR on code but plateauing at 1.785$\times$ (Llama) and 1.599$\times$ (Qwen) on Spec-Bench where exact reuse is sparse. Pairing retrieval with modern neural hosts breaks this ceiling: EAGLE-3, DFlash, and CaDDTree with \method{} outperform all five standalone methods across every model and workload, reaching 2.441--3.418$\times$ on Spec-Bench while scaling end-to-end throughput directly with the underlying drafter.

\section{Analysis}
\label{sec:analysis}
\begin{figure*}[t]
\centering
\includegraphics[width=\textwidth]{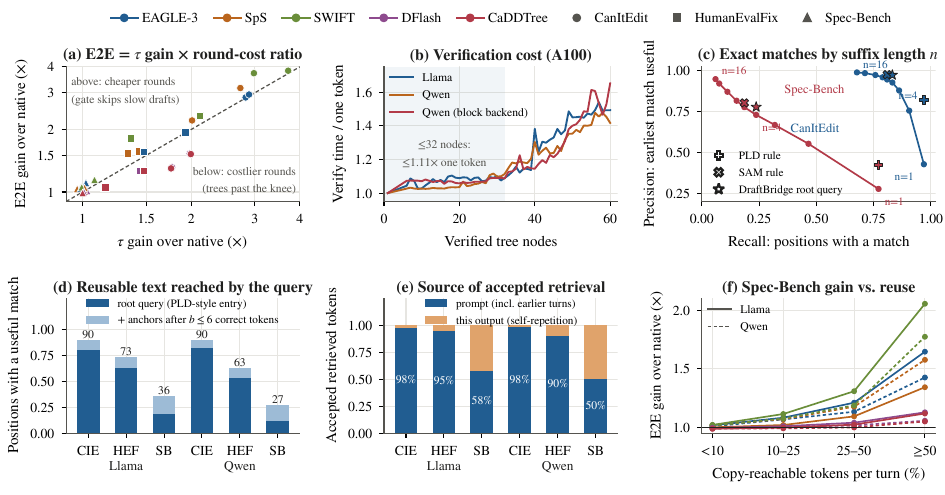}
\caption{Why the gains differ (Appendix~\ref{app:analysis}). (a) Gain over the native host against $\tau$ gain (dashed: equal). (b) Median verification time by tree nodes, relative to one token. (c) Recall (the last $n$ tokens occur earlier) and precision (their earliest occurrence continues correctly) of exact matches at every AR output position, $n=1$ to 16, with the PLD rule, the SAM rule, and \method{}'s root query. (d) Positions with a useful exact match for the root query and for anchors after up to six correct predicted tokens. (e) Source of accepted retrieved tokens. (f) Spec-Bench gain over the native host by the copy-reachable share of a turn. CIE, HEF, SB: CanItEdit, HumanEvalFix, Spec-Bench.}
\label{fig:insight}
\end{figure*}

We analyze the traces of all 30 runs and replay the retrieval rules on the AR outputs (Appendix~\ref{app:analysis}).

\paragraph{Cost-aware gating and verification cost.}
\method{} commits the same tokens as its host, so its speedup over the native host equals its $\tau$ gain times the ratio of native to augmented round time (Figure~\ref{fig:insight}a). On EAGLE-3, $\tau$ gains pass directly into end-to-end speedup (e.g., Llama CanItEdit: $\tau$ 2.83$\times$, E2E 2.85$\times$). Across our five hosts, native drafting-to-verification cost spans 24$\times$, from 0.12--0.22 on EAGLE-3, DFlash, and CaDDTree to 0.90--2.90 on SpS and SWIFT (Table~\ref{tab:mechanism}). Because $\rho{=}0.5$ operates on measured timing ratios rather than host identity, it sits in a wide separation band across our evaluated hosts: fast drafters stay at 0.06--0.33 and skip 0.0\% of drafts across all 18 settings, whereas on SpS and SWIFT the gate skips nearly all post-warmup root-matched rounds of width ${\ge}6$ (100\% on Spec-Bench; up to 30.4\% of all rounds, bounded by root-match frequency rather than $\rho$), making their rounds 1.03--1.33$\times$ cheaper so end-to-end speedup exceeds the $\tau$ gain. On DFlash and CaDDTree, expanding the verified tree from 10--20 to 23--45 nodes on code incurs only modest per-round verification cost relative to the resulting $\tau$ gains: on our A100, up to 32 nodes verify within 1.12$\times$ of a single token, whereas 60 nodes rise to 1.42--1.65$\times$ (Figure~\ref{fig:insight}b). The fixed pruning floor $\theta{=}0.05$ therefore keeps verification near this memory-bound regime, admitting retrieved branches only where their estimated acceptance mass justifies the added verification cost.

\paragraph{Horizon extension and match precision.}
Draft-conditioned queries recover reusable text after root misses and extend fully accepted host drafts. Across the ten Spec-Bench settings, rounds where the root query missed accounted for 33{,}644 of the 49{,}106 accepted retrieval-only tokens from merged rounds (47--99\% per setting), and 80{,}071 of 253{,}450 tokens on CanItEdit (13--67\%). On the code workloads, 56.1--75.1\% of these tokens for DFlash and CaDDTree followed a fully accepted host path that filled the 10-token Llama block or the 16-token Qwen block, counting the root; the target verified and committed these continuations beyond the block in the same round. Consistent with these trace counts, replaying up to six correct draft tokens raises useful-match coverage on Spec-Bench from a root-only ceiling of 11.4--18.5\% to 27.3--36.2\% (Figure~\ref{fig:insight}d).

Short root matches trade precision for coverage (Figure~\ref{fig:insight}c). On Spec-Bench, PLD's chosen continuation starts with an incorrect token at 44.5--47.2\% of evaluated output positions, versus only 4.9--5.3\% where \method{}'s root query returns continuations with no correct next token. For fast neural hosts (EAGLE-3, DFlash, and CaDDTree), this roughly 9$\times$ higher false-trigger rate explains why replacing their drafts with PLD continuations slows decoding (Section~\ref{sec:controls}). On Llama CanItEdit, among positions with a 1-gram hit, retaining up to eight occurrences increases the share with a correct next token from 43\% to 84\%. Of the accepted retrieved tokens with an attributed source, 89.8--98.5\% on code come from the prompt and 42--50\% on Spec-Bench come from the current output (Figure~\ref{fig:insight}e).

\begin{table}[t]
\centering
\small
\setlength{\tabcolsep}{3.6pt}
\fittable{%
\begin{tabular}{llrrrrr}
\toprule
& & Native & \multicolumn{4}{c}{Speedup over native} \\
\cmidrule(lr){4-7}
Data & Host & (s) & Root & Fixed & Full & Other $\lambda$ \\
\midrule
\multirow{5}{*}{CanItEdit} & EAGLE-3 & 757.7 & 2.717 & 2.763 & \textbf{2.850} & 2.009 \\
 & SpS & 791.5 & \textbf{2.301} & 1.924 & 2.208 & 1.544 \\
 & SWIFT & 1635.1 & \textbf{3.885} & 3.464 & 3.831 & 2.752 \\
 & DFlash & 323.5 & 1.483 & 1.509 & \textbf{1.528} & 1.215 \\
 & CaDDTree & 311.0 & 1.492 & 1.516 & \textbf{1.521} & 1.193 \\
\midrule
\multirow{5}{*}{Spec-Bench} & EAGLE-3 & 1511.3 & 1.016 & 1.052 & \textbf{1.106} & 1.059 \\
 & SpS & 3150.5 & 1.032 & 1.023 & \textbf{1.036} & 1.013 \\
 & SWIFT & 3622.4 & 1.136 & 1.113 & \textbf{1.147} & 1.144 \\
 & DFlash & 1431.9 & 0.965 & \textbf{1.013} & 1.012 & 0.969 \\
 & CaDDTree & 1231.7 & 0.955 & \textbf{1.008} & 1.002 & 0.952 \\
\bottomrule
\end{tabular}}
\caption{Component study on Llama. Root: root-only retrieval that replaces the draft with the retrieved chain on a match. Fixed: draft-conditioned queries and shared-prefix merge with the budget always filled, without gate or threshold. Full: \method{}. Other $\lambda$: \method{} with the other workload preset ($\lambda{=}5$ on CanItEdit, $\lambda{=}39$ on Spec-Bench). Bold: fastest among Root, Fixed, and Full.}
\label{tab:ladder}
\end{table}

\paragraph{Component ablation.}
Table~\ref{tab:ladder} isolates each component on Llama across all five hosts. Replacing draft-conditioned merging with root-only substitution (\emph{Root}) drops strong block drafters below native throughput on Spec-Bench (0.965$\times$ on DFlash, 0.955$\times$ on CaDDTree) and trails \method{} on EAGLE-3, DFlash, and CaDDTree on CanItEdit because it discards neural predictions on every root hit and cannot query past root misses. Conversely, keeping draft-conditioned merging while removing the cost-aware gate and mass threshold (\emph{Fixed}) slows high-draft-cost hosts by 9.6--12.9\% on CanItEdit (SpS: 2.208$\times \to$ 1.924$\times$; SWIFT: 3.831$\times \to$ 3.464$\times$) and reduces EAGLE-3's Spec-Bench gain (1.106$\times \to$ 1.052$\times$). Combining both mechanisms (\emph{Full}) delivers strong, robust speedups across all five hosts under one fixed rule. Isolating the gate policy alone at fixed pruning floor $\theta{=}0.05$ on the development splits (Table~\ref{tab:gate-ablation}, Appendix~\ref{app:rule}) confirms its bidirectional benefit: enabling the cost-aware gate speeds up slow hosts (SpS, SWIFT) by 1.118--1.133$\times$ over disabling the gate, while matching no-gate throughput on fast block drafters and avoiding the 2.8--2.9\% (Llama) and 5.1--5.5\% (Qwen) slowdowns caused by unconditionally skipping drafts. Finally, swapping the workload continuation cap (\emph{Other $\lambda$}) confirms task-level sensitivity: $\lambda{=}5$ increases wall time by 25.7--43.0\% on CanItEdit, while $\lambda{=}39$ pushes DFlash and CaDDTree below native throughput on Spec-Bench (0.969$\times$, 0.952$\times$).

\paragraph{Reuse sensitivity and system overhead.}
Across general-purpose generation, \method{}'s speedup scales monotonically with reusable context density rather than task label (Figure~\ref{fig:insight}f). On Spec-Bench turns with under 10\% copy-reachable tokens, \method{} maintains near-parity throughput across all hosts (0.987--1.020$\times$), while turns with at least 50\% copy-reachable tokens gain 1.050--2.055$\times$. This low-reuse robustness is enabled by lightweight CPU-side execution: indexing, multi-anchor querying, and shared-prefix merging incur zero GPU memory overhead and take only 0.19--0.28\,ms per round for sources up to 2{,}048 tokens---less than 1\% of target verification latency (32--49\,ms).

\section{Conclusion}
\method{} uses a host's neural draft to reach reusable context before the target confirms it, merging retrieved and neural paths under one verification budget and a cost-aware gate. With one fixed rule across five hosts and two 8B targets, it speeds up every host on CanItEdit and HumanEvalFix by 1.052--3.831$\times$ and accelerates seven of ten settings on the general-purpose Spec-Bench suite by up to 1.15$\times$ while maintaining parity on the remaining block-diffusion hosts. With EAGLE-3, DFlash, and CaDDTree, the augmented host beats five standalone retrieval methods on every workload. Our analysis and ablations yield three broader lessons for hybrid speculative decoding: (i) retrieval is most effective as an orthogonal horizon extender spliced onto neural drafts rather than a standalone substitute; (ii) online timing ratios cleanly separate fast and slow drafters across a 24$\times$ cost span without host-specific tuning; and (iii) respecting match precision and the hardware verification knee prevents retrieval from degrading strong drafters on general text. Extending draft-conditioned retrieval to cross-request corpora and continuous-batching serving engines is a natural next step.

\section*{Limitations}
First, as a single-request context-reuse extension, \method{}'s gains depend on the amount of reusable text in the prompt and current output, and it uses a workload-level preset for the continuation cap $\lambda$ (code reuse vs.\ general text). Combining per-request indexing with cross-request or corpus-level sources and adapting $\lambda$ online from match statistics are natural directions for future work.
Second, our evaluation focuses on single-request greedy decoding on two 8B models. Extending \method{} to sampling-based decoding, larger models, and high-throughput serving engines with continuous batching---where verification becomes more compute-bound and narrows the free-verification regime (Figure~\ref{fig:insight}b)---remains important future work.
\section*{Ethical Considerations}
The target model determines accepted tokens, and reuse draws on the prompt and committed output of the current request. Deployment requires the target model's application-level validation and safeguards. Datasets, models, and released artifacts remain subject to their licenses and data-use conditions.

\bibliography{references}
\appendix
\makeatletter
\setlength{\@fptop}{0pt}
\setlength{\@fpsep}{16pt}
\setlength{\@fpbot}{0pt plus 1fil}
\setlength{\@dblfptop}{0pt}
\setlength{\@dblfpsep}{16pt}
\setlength{\@dblfpbot}{0pt plus 1fil}
\makeatother
\section{Algorithm and Greedy Verification Semantics}
\label{app:algorithm}
\begin{table}[t]
\centering
\small
\fittable{%
\begin{tabular}{lr}
\toprule
Setting & Value \\
\midrule
Source & prompt + committed output \\
Query widths $W$ & 8, 6, 4 \\
Occurrences per query & $\le 8$ \\
Continuation length $\lambda$ (code reuse) & 39$^\ast$ \\
Continuation length $\lambda$ (general) & 5 \\
Verification budget $B$ (incl.\ root) & 60 \\
Mass threshold $\theta$ & 0.05 \\
Gate: minimum root match $g$ & 6 tokens \\
Gate: drafting/verification ratio $\rho$ & 0.5 \\
Gate: drafted rounds before skipping $m$ & 3 \\
\bottomrule
\end{tabular}}
\caption{\method{} settings. All hosts share the same defaults for each workload type. $^\ast$Qwen3-8B uses $\lambda{=}20$ on HumanEvalFix.}
\label{tab:method-settings}
\end{table}

\paragraph{Round structure.}
One round of \method{} on any host proceeds as follows, with the settings of Table~\ref{tab:method-settings}.
(1) \emph{Gate.} Query the root anchor $a_0$ at widths $8,6$. If it matches, at least $m$ rounds of the request have been drafted, and the median drafting time of those rounds is at least $\rho$ times their median verification time, select the chain $r_t\mathbin\Vert u^\ast$ and proceed directly to step~5.
(2) \emph{Draft.} Call the host unchanged to obtain $\mathcal T_t$ and $\sigma$.
(3) \emph{Query.} Walk from $r_t$ along the highest-scoring children of $\mathcal T_t$; at every anchor, query the widths in decreasing order and collect the continuations of the first matching width, each of at most $\lambda$ tokens.
(4) \emph{Merge and allocate.} Insert neural and retrieved paths into one trie, score edges with Eq.~\ref{eq:mixture}, and select nodes best-first by prefix mass until reaching $B$ nodes or a mass below $\theta$. If no retrieved node is selected, keep $\mathcal T_t$.
(5) \emph{Verify and commit.} Verify the tree with the host's verifier, commit the accepted path, set the next pending root, and append the committed tokens to $S_t$ and its index.

\paragraph{Greedy verification.}
Assume target arithmetic at each prefix matches AR. The root is the target's argmax, and a child is accepted only when it equals the target argmax on the accepted prefix. An unmatched argmax becomes the next pending root. By induction over rounds, the committed sequence equals the greedy AR sequence under identical stopping rules, whatever the host drafted and whatever was retrieved. Proposals affect only how many tokens each verification commits. Accepted tokens update the KV cache, the host's state, and the source index together; the pending root stays outside the confirmed prefix until it is committed. In every run reported here, we compare each configuration with AR request by request and find identical output tokens, inputs, and stop reasons.

\paragraph{Host integration.}
\method{} calls the host's drafting and verification code without modification. For EAGLE-3 and SpS, the host synchronizes its drafter state with the committed prefix before drafting, as in the native loop; this synchronization counts as drafting time for the gate. For DFlash and CaDDTree, the draft tree and scores come from the same diffusion forward used by the native host. When the gate sends a retrieved chain, the host's drafter state is brought up to date in the next drafted round.

\section{Selection of the Rule and the Presets}
\label{app:rule}
\begin{table}[t]
\centering
\small
\setlength{\tabcolsep}{3.4pt}
\fittable{%
\begin{tabular}{lrrrrr}
\toprule
& \multicolumn{3}{c}{Dev wall time (s) $\downarrow$} & \multicolumn{2}{c}{Cost-aware speedup} \\
\cmidrule(lr){2-4}\cmidrule(lr){5-6}
Host & No gate & Always-skip & Cost-aware & vs.\ No gate & vs.\ Always-skip \\
\midrule
EAGLE-3 & 272.2 & \textbf{268.5} & 272.7 & 0.998$\times$ & 0.985$\times$ \\
SpS & 421.7 & \textbf{373.8} & 377.2 & 1.118$\times$ & 0.991$\times$ \\
SWIFT & 541.3 & \textbf{475.7} & 477.9 & 1.133$\times$ & 0.996$\times$ \\
DFlash & 235.8 & 242.4 & \textbf{235.5} & 1.001$\times$ & 1.029$\times$ \\
CaDDTree & \textbf{220.8} & 227.0 & \textbf{220.8} & 1.000$\times$ & 1.028$\times$ \\
\midrule
5-host norm.\ sum $\downarrow$ & 4.901 & 4.711 & \textbf{4.680} & --- & --- \\
\bottomrule 
\end{tabular}}
\caption{Isolated gate-policy ablation on Llama across the disjoint development splits (70 CanItEdit + 40 HumanEvalFix requests, summed wall time) at fixed pruning floor $\theta{=}0.05$ and $\lambda{=}20$ (SpS at $k{=}3$). \emph{No gate} always drafts and merges; \emph{Always-skip} skips drafting on any root match of width $\ge 6$; \emph{Cost-aware} applies the online timing gate ($\rho{=}0.5, m{=}3$). Bottom row sums each host's wall time normalized by \emph{Fixed} (lower is faster).}
\label{tab:gate-ablation}
\end{table}

\paragraph{Gate policy and defaults.}
All tree-allocation defaults---budget $B{=}60$, pruning floor $\theta{=}0.05$, and query widths $W{=}(8,6,4)$---are fixed globally across all hosts and targets, analogous to fixed depth and probability cutoffs in suffix-tree drafting \citep{oliaro2025suffix}, and verified on disjoint development splits (70 CanItEdit and 40 HumanEvalFix requests). To isolate the cost-aware gate itself, Table~\ref{tab:gate-ablation} compares three gate policies on Llama at fixed $\theta{=}0.05$ over the combined 110 development requests: \emph{No gate} (always draft and merge), \emph{Always-skip} (skip drafting on any root match of width $\ge 6$), and \emph{Cost-aware} ($\rho{=}0.5, m{=}3$). Disabling the gate penalizes high-draft-cost hosts (cost-aware achieves 1.118$\times$ on SpS and 1.133$\times$ on SWIFT over no gate), whereas unconditionally skipping drafts slows fast block drafters by 2.8--2.9\% on Llama (and 5.1--5.5\% on Qwen: 313.2 vs.\ 297.9\,s on DFlash, 285.5 vs.\ 270.5\,s on CaDDTree). The cost-aware gate yields the lowest five-host normalized time overall (4.680 vs.\ 4.901 for no gate and 4.711 for always-skip). Query widths $8,6,4$ were kept because longer width sets were not better by more than 1\%.
\paragraph{Continuation length.}
For code reuse, $\lambda{=}39$ reduced the five-host normalized wall-time sum relative to $\lambda{=}20$ on the development splits by 3.17\% on Llama and 2.11\% on Qwen, with no host more than 0.5\% slower. For general generation, where reusable spans are shorter, we use $\lambda{=}5$; longer caps increase verification overhead on low-reuse prompts (Table~\ref{tab:ladder}).

\paragraph{Host settings.}
The SpS chain length was chosen per target to yield the fastest native host on the development splits (9 tokens for Llama from $\{3, 7, 9, 11, 13\}$; 5 tokens for Qwen from $\{1, 2, 3, 4, 5, 7\}$).

\section{Measurement Protocol}
\label{app:protocol}
\begin{table*}[t]
\centering
\small
\setlength{\tabcolsep}{4.2pt}
\fittable{%
\begin{tabular}{lllrrrrrrrr}
\toprule
& & & & \multicolumn{2}{c}{Speedup over AR} & & \multicolumn{2}{c}{Tokens / target step} & \multicolumn{2}{c}{Time of +DraftBridge vs.} \\
\cmidrule(lr){5-6}\cmidrule(lr){8-9}\cmidrule(lr){10-11}
Model & Dataset & Host & AR (s) & Native & +DB & +DB / Native & Native & +DB & SAM lookup & PLD lookup \\
\midrule
\multirow{5}{*}{Llama} & \multirow{5}{*}{CanItEdit} & EAGLE-3 & 1786.5 & 2.36 & 6.72 & \textbf{2.850} & 4.92 & 13.92 & ${-}16.7$\% & ${-}30.2$\% \\
 &  & SpS & 1785.4 & 2.26 & 4.98 & \textbf{2.208} & 8.77 & 17.62 & ${-}6.1$\% & ${-}12.1$\% \\
 &  & SWIFT & 1785.3 & 1.09 & 4.18 & \textbf{3.831} & 2.29 & 8.52 & ${-}10.2$\% & ${-}1.7$\% \\
 &  & DFlash & 1784.5 & 5.52 & 8.43 & \textbf{1.528} & 7.25 & 14.35 & ${-}15.6$\% & ${-}42.0$\% \\
 &  & CaDDTree & 1785.8 & 5.74 & 8.73 & \textbf{1.521} & 7.87 & 15.69 & ${-}15.4$\% & ${-}42.9$\% \\
\midrule
\multirow{5}{*}{Llama} & \multirow{5}{*}{HumanEvalFix} & EAGLE-3 & 2094.8 & 2.85 & 5.52 & \textbf{1.935} & 5.64 & 10.86 & ${-}10.2$\% & ${-}34.1$\% \\
 &  & SpS & 2090.8 & 1.89 & 2.96 & \textbf{1.567} & 7.26 & 10.42 & ${-}2.9$\% & ${-}9.9$\% \\
 &  & SWIFT & 2089.9 & 1.17 & 2.72 & \textbf{2.326} & 2.51 & 5.30 & ${-}6.9$\% & ${-}3.3$\% \\
 &  & DFlash & 2090.6 & 4.48 & 5.66 & \textbf{1.261} & 5.70 & 8.24 & ${-}7.0$\% & ${-}38.5$\% \\
 &  & CaDDTree & 2089.5 & 4.94 & 6.25 & \textbf{1.267} & 6.63 & 9.78 & ${-}6.9$\% & ${-}40.9$\% \\
\midrule
\multirow{5}{*}{Qwen} & \multirow{5}{*}{CanItEdit} & EAGLE-3 & 1920.0 & 2.11 & 6.21 & \textbf{2.943} & 4.08 & 11.79 & ${-}12.4$\% & ${-}23.4$\% \\
 &  & SpS & 1948.1 & 1.38 & 4.37 & \textbf{3.162} & 5.57 & 15.24 & ${-}9.1$\% & ${-}3.2$\% \\
 &  & SWIFT & 1906.8 & 1.05 & 3.92 & \textbf{3.728} & 3.86 & 11.51 & ${-}8.6$\% & ${+}4.1$\% \\
 &  & DFlash$^\dagger$ & 2325.7 & 7.95 & 10.44 & \textbf{1.312} & 10.68 & 18.89 & ${-}17.9$\% & ${-}47.8$\% \\
 &  & CaDDTree$^\dagger$ & 2322.3 & 8.36 & 10.86 & \textbf{1.299} & 11.68 & 20.54 & ${-}17.6$\% & ${-}49.1$\% \\
\midrule
\multirow{5}{*}{Qwen} & \multirow{5}{*}{HumanEvalFix$^\ast$} & EAGLE-3 & 2494.9 & 2.50 & 3.89 & \textbf{1.558} & 4.62 & 6.83 & ${-}3.2$\% & ${-}22.7$\% \\
 &  & SpS & 2517.2 & 1.10 & 1.69 & \textbf{1.534} & 4.24 & 5.66 & ${-}2.6$\% & ${+}6.7$\% \\
 &  & SWIFT & 2493.8 & 1.07 & 1.95 & \textbf{1.813} & 3.72 & 5.06 & ${-}2.2$\% & ${+}8.9$\% \\
 &  & DFlash$^\dagger$ & 3007.2 & 4.89 & 5.15 & \textbf{1.054} & 6.14 & 7.02 & ${-}3.0$\% & ${-}37.9$\% \\
 &  & CaDDTree$^\dagger$ & 3012.7 & 5.67 & 5.97 & \textbf{1.052} & 7.42 & 8.57 & ${-}2.9$\% & ${-}41.4$\% \\
\bottomrule
\end{tabular}}
\caption{Relative comparison on the code-reuse workloads (speedups over AR and $\tau$ of all configurations are in Table~\ref{tab:main}). +DB is the host with \method{}; +DB/Native is the speedup over the unmodified host in the same run. Tokens per target step count committed tokens per verification forward. The last two columns give the time of +DB relative to the host with the SAM or PLD lookup control (negative: \method{} is faster). $^\dagger$Official block-diffusion backend, timed against its own AR (Appendix~\ref{app:protocol}). $^\ast$$\lambda{=}20$.}
\label{tab:code-rel}
\end{table*}

\begin{table*}[t]
\centering
\small
\setlength{\tabcolsep}{4.2pt}
\fittable{%
\begin{tabular}{llrrrrrrrr}
\toprule
& & & \multicolumn{2}{c}{Speedup over AR} & \multicolumn{3}{c}{+DB / Native} & \multicolumn{2}{c}{Time of +DB vs.} \\
\cmidrule(lr){4-5}\cmidrule(lr){6-8}\cmidrule(lr){9-10}
Model & Host & AR (s) & Native & +DB & All & Min group & Max group & SAM lookup & PLD lookup \\
\midrule
\multirow{5}{*}{Llama} & EAGLE-3 & 4202.8 & 2.78 & 3.08 & \textbf{1.106} & 1.040 & 1.129 & ${-}6.2$\% & ${-}25.2$\% \\
 & SpS & 4200.7 & 1.33 & 1.38 & \textbf{1.036} & 1.004 & 1.049 & ${+}0.3$\% & ${+}6.1$\% \\
 & SWIFT & 4199.3 & 1.16 & 1.33 & \textbf{1.147} & 1.037 & 1.171 & ${-}2.4$\% & ${+}12.4$\% \\
 & DFlash & 4198.0 & 2.93 & 2.97 & \textbf{1.012} & 0.999 & 1.015 & ${-}2.2$\% & ${-}27.6$\% \\
 & CaDDTree & 4199.4 & 3.41 & 3.42 & \textbf{1.002} & 0.989 & 1.012 & ${-}1.7$\% & ${-}31.2$\% \\
\midrule
\multirow{5}{*}{Qwen} & EAGLE-3 & 4859.3 & 2.34 & 2.44 & \textbf{1.041} & 0.994 & 1.069 & ${-}3.8$\% & ${-}18.3$\% \\
 & SpS & 4817.0 & 0.86 & 0.90 & \textbf{1.049} & 1.002 & 1.056 & ${-}1.7$\% & ${+}14.2$\% \\
 & SWIFT & 4863.5 & 1.02 & 1.08 & \textbf{1.055} & 1.005 & 1.068 & ${-}1.2$\% & ${+}17.5$\% \\
 & DFlash$^\dagger$ & 5815.7 & 2.58 & 2.58 & \textbf{0.999} & 0.986 & 1.008 & ${-}1.6$\% & ${-}25.5$\% \\
 & CaDDTree$^\dagger$ & 5856.1 & 3.22 & 3.19 & \textbf{0.990} & 0.982 & 0.999 & ${-}1.6$\% & ${-}31.2$\% \\
\bottomrule
\end{tabular}}
\caption{Relative comparison on Spec-Bench (480 questions, 560 turns). ``All'' covers every turn; the group columns give the smallest and largest speedup over the six task groups (Appendix~\ref{app:specbench}). Other columns and $^\dagger$ as in Table~\ref{tab:code-rel}.}
\label{tab:specbench-rel}
\end{table*}

\begin{table*}[t]
\centering
\small
\fittable{%
\begin{tabular}{lllrrrrrr}
\toprule
& & & \multicolumn{2}{c}{+DB / Native} & \multicolumn{4}{c}{Tokens per target step} \\
\cmidrule(lr){4-5}\cmidrule(lr){6-9}
Model & Dataset & Host & Ratio & 95\% interval & Native & +DB & SAM lookup & PLD lookup \\
\midrule
Llama & CanItEdit & EAGLE-3 & 2.850 & [2.449, 3.236] & 4.92 & 13.92 & 9.01 & 5.74 \\
 &  & SpS & 2.208 & [2.004, 2.410] & 8.77 & 17.62 & 10.92 & 6.16 \\
 &  & SWIFT & 3.831 & [3.290, 4.388] & 2.29 & 8.52 & 6.44 & 5.08 \\
 &  & DFlash & 1.528 & [1.450, 1.600] & 7.25 & 14.35 & 9.11 & 5.64 \\
 &  & CaDDTree & 1.521 & [1.440, 1.597] & 7.87 & 15.69 & 9.76 & 5.79 \\
\midrule
Llama & HumanEvalFix & EAGLE-3 & 1.935 & [1.826, 2.058] & 5.64 & 10.86 & 8.19 & 4.58 \\
 &  & SpS & 1.567 & [1.505, 1.635] & 7.26 & 10.42 & 8.20 & 4.51 \\
 &  & SWIFT & 2.326 & [2.176, 2.494] & 2.51 & 5.30 & 4.60 & 3.37 \\
 &  & DFlash & 1.261 & [1.228, 1.298] & 5.70 & 8.24 & 6.54 & 3.94 \\
 &  & CaDDTree & 1.267 & [1.231, 1.306] & 6.63 & 9.78 & 7.58 & 4.25 \\
\midrule
Llama & Spec-Bench & EAGLE-3 & 1.106 & [1.086, 1.130] & 5.26 & 5.38 & 5.28 & 3.03 \\
 &  & SpS & 1.036 & [1.027, 1.046] & 5.09 & 4.92 & 5.03 & 2.95 \\
 &  & SWIFT & 1.147 & [1.120, 1.177] & 2.34 & 2.52 & 2.54 & 2.04 \\
 &  & DFlash & 1.012 & [1.008, 1.016] & 3.73 & 3.84 & 3.72 & 2.45 \\
 &  & CaDDTree & 1.002 & [0.998, 1.007] & 4.67 & 4.74 & 4.63 & 2.76 \\
\midrule
Qwen & CanItEdit & EAGLE-3 & 2.943 & [2.491, 3.425] & 4.08 & 11.79 & 8.33 & 5.65 \\
 &  & SpS & 3.162 & [2.758, 3.614] & 5.57 & 15.24 & 9.64 & 5.87 \\
 &  & SWIFT & 3.728 & [3.173, 4.362] & 3.86 & 11.51 & 8.26 & 5.49 \\
 &  & DFlash$^\dagger$ & 1.312 & [1.249, 1.374] & 10.68 & 18.89 & 10.91 & 6.20 \\
 &  & CaDDTree$^\dagger$ & 1.299 & [1.234, 1.362] & 11.68 & 20.54 & 11.56 & 6.37 \\
\midrule
Qwen & HumanEvalFix & EAGLE-3 & 1.558 & [1.482, 1.650] & 4.62 & 6.83 & 6.19 & 3.78 \\
 &  & SpS & 1.534 & [1.470, 1.608] & 4.24 & 5.66 & 5.25 & 3.34 \\
 &  & SWIFT & 1.813 & [1.710, 1.935] & 3.72 & 5.06 & 4.84 & 3.16 \\
 &  & DFlash$^\dagger$ & 1.054 & [1.041, 1.066] & 6.14 & 7.02 & 6.14 & 3.58 \\
 &  & CaDDTree$^\dagger$ & 1.052 & [1.039, 1.066] & 7.42 & 8.57 & 7.32 & 3.95 \\
\midrule
Qwen & Spec-Bench & EAGLE-3 & 1.041 & [1.033, 1.050] & 4.07 & 4.02 & 4.00 & 2.56 \\
 &  & SpS & 1.049 & [1.041, 1.058] & 3.22 & 3.26 & 3.19 & 2.21 \\
 &  & SWIFT & 1.055 & [1.044, 1.068] & 2.89 & 2.87 & 2.90 & 2.05 \\
 &  & DFlash$^\dagger$ & 0.999 & [0.997, 1.002] & 3.22 & 3.25 & 3.18 & 2.19 \\
 &  & CaDDTree$^\dagger$ & 0.990 & [0.988, 0.993] & 4.15 & 4.15 & 4.07 & 2.51 \\
\bottomrule
\end{tabular}}
\caption{Speedup of \method{} over the native host with 95\% paired bootstrap intervals (10{,}000 draws), resampling source files for CanItEdit, tasks for HumanEvalFix, and conversations within task groups for Spec-Bench; native and \method{} times of a resampled unit stay together. The intervals describe variation over requests within one measurement run, not run-to-run timing noise. Right: committed tokens per verification forward.}
\label{tab:ci-tokens}
\end{table*}

\begin{table*}[t]
\centering
\small
\fittable{%
\begin{tabular}{lllrrrrr}
\toprule
& & & Native & \multicolumn{4}{c}{Host + \method{}} \\
\cmidrule(lr){4-4}\cmidrule(lr){5-8}
Model & Dataset & Host & Draft / verify & Draft skipped (\%) & Found only via $b{\geq}1$ (\%) & Tokens from retrieval (\%) & Query + merge (\%) \\
\midrule
Llama & CanItEdit & EAGLE-3 & 0.18 & 0.0 & 29.5 & 67.8 & 0.8 \\
 &  & SpS & 2.63 & 30.4 & 66.3 & 29.1 & 0.3 \\
 &  & SWIFT & 0.94 & 21.0 & 12.5 & 30.6 & 0.2 \\
 &  & DFlash & 0.16 & 0.0 & 31.5 & 61.6 & 1.0 \\
 &  & CaDDTree & 0.18 & 0.0 & 29.6 & 60.4 & 0.8 \\
\midrule
Llama & HumanEvalFix & EAGLE-3 & 0.19 & 0.0 & 24.6 & 51.0 & 0.7 \\
 &  & SpS & 2.65 & 19.0 & 43.7 & 15.1 & 0.3 \\
 &  & SWIFT & 0.99 & 15.8 & 8.2 & 9.1 & 0.2 \\
 &  & DFlash & 0.17 & 0.0 & 22.7 & 47.1 & 0.9 \\
 &  & CaDDTree & 0.17 & 0.0 & 21.2 & 46.0 & 0.8 \\
\midrule
Llama & Spec-Bench & EAGLE-3 & 0.22 & 0.0 & 26.4 & 6.4 & 0.5 \\
 &  & SpS & 2.64 & 10.4 & 40.8 & 3.4 & 0.2 \\
 &  & SWIFT & 0.90 & 11.4 & 8.1 & 3.2 & 0.1 \\
 &  & DFlash & 0.17 & 0.0 & 21.3 & 5.7 & 0.6 \\
 &  & CaDDTree & 0.18 & 0.0 & 20.5 & 4.7 & 0.5 \\
\midrule
Qwen & CanItEdit & EAGLE-3 & 0.17 & 0.0 & 22.1 & 69.9 & 0.6 \\
 &  & SpS & 2.90 & 28.7 & 41.8 & 29.8 & 0.2 \\
 &  & SWIFT & 2.26 & 28.3 & 22.4 & 23.2 & 0.2 \\
 &  & DFlash$^\dagger$ & 0.12 & 0.0 & 35.7 & 56.1 & 0.9 \\
 &  & CaDDTree$^\dagger$ & 0.13 & 0.0 & 32.4 & 55.0 & 0.8 \\
\midrule
Qwen & HumanEvalFix & EAGLE-3 & 0.18 & 0.0 & 18.3 & 38.1 & 0.5 \\
 &  & SpS & 2.75 & 16.8 & 21.9 & 9.8 & 0.1 \\
 &  & SWIFT & 2.15 & 17.2 & 13.0 & 7.4 & 0.1 \\
 &  & DFlash$^\dagger$ & 0.13 & 0.0 & 22.7 & 28.3 & 0.7 \\
 &  & CaDDTree$^\dagger$ & 0.14 & 0.0 & 19.2 & 27.3 & 0.5 \\
\midrule
Qwen & Spec-Bench & EAGLE-3 & 0.19 & 0.0 & 22.0 & 3.4 & 0.4 \\
 &  & SpS & 2.66 & 5.3 & 21.0 & 3.8 & 0.1 \\
 &  & SWIFT & 1.68 & 7.2 & 11.5 & 2.2 & 0.1 \\
 &  & DFlash$^\dagger$ & 0.13 & 0.0 & 18.1 & 2.5 & 0.6 \\
 &  & CaDDTree$^\dagger$ & 0.14 & 0.0 & 15.9 & 2.1 & 0.3 \\
\bottomrule
\end{tabular}}
\caption{Where the gains come from. Draft / verify: total drafting time (including state synchronization) over total verification time of the native host. Draft skipped: rounds in which the gate sent a retrieved chain instead of drafting. Found only via $b{\geq}1$: drafted rounds whose retrieved continuations all came from anchors that contain predicted tokens, i.e., the root query alone found no match. Tokens from retrieval: committed tokens that only retrieval proposed in merged trees; tokens committed from gate-sent chains are not included, so this is a lower bound. Query + merge: time spent in draft-conditioned queries and the merge, as a share of E2E time.}
\label{tab:mechanism}
\end{table*}

\paragraph{Runs.}
Each target--host--workload setting is one run containing AR, the native host, \method{}, and the two lookup controls, plus the component variants on Llama CanItEdit and Spec-Bench. Requests are decoded once per configuration, and the order of configurations rotates with the request index. A warm-up of eight tokens per configuration on a separate prompt precedes timing on an exclusive GPU. Each host runs in its official inference backend and is timed against that backend's AR, with identical token-for-token outputs across all backends and configurations; Qwen3-8B HumanEvalFix uses $\lambda{=}20$.

\paragraph{Uncertainty.}
Table~\ref{tab:ci-tokens} gives paired bootstrap intervals for the speedup of \method{} over the native host. Resampling units are source files (CanItEdit), tasks (HumanEvalFix), and conversations within task groups (Spec-Bench). The intervals capture how the speedup varies over requests within one run. They do not capture run-to-run timing variation, which repeated AR runs put at about 0.3\%.

\section{Analysis Protocol}
\label{app:analysis}
Section~\ref{sec:analysis} uses two sources. \emph{Traces}: every round of the AR, native, and \method{} runs of the 30 settings records the verified tree, the accepted path, the queried and matching anchors, the nodes that only retrieval proposed, and the drafting, merging, and verification times. The source of an accepted retrieved run is the earliest position in the source that matches the run and the four tokens before it. \emph{Replay}: on the AR outputs, which are identical across hosts, the target's token at every output position is the root, and queries end at it and search the prompt and the output before it. A match is useful if the next token after the occurrence equals the next output token. The PLD rule takes the earliest occurrence of the longest matching suffix of 3 to 1 tokens and continues up to 10 tokens; the SAM rule takes the earliest occurrence of the longest matching suffix if it has at least 5 tokens and continues up to 16 (code) or 40 (Spec-Bench) tokens; the root query of \method{} uses the widths, occurrence limit, and $\lambda$ of Table~\ref{tab:method-settings}. A token is copy-reachable if it follows an earlier occurrence of a suffix of at least four tokens that ends at the root. Anchors with $b$ predicted tokens take the next $b$ output tokens as the prediction, so they give an upper bound on what a host provides. Tokens that both the host and retrieval proposed count as host tokens. Verification times in Figure~\ref{fig:insight}b are medians per node count over all modes and runs, relative to the median for one token; the two Qwen backends are shown separately.

\section{Spec-Bench by Task Group}
\label{app:specbench}
\begin{table*}[t]
\centering
\small
\setlength{\tabcolsep}{3.4pt}
\renewcommand{\arraystretch}{0.9}
\fittable{%
\begin{tabular}{llrrrrrrrrrrrrrr}
\toprule
& & \multicolumn{7}{c}{Llama-3.1-8B} & \multicolumn{7}{c}{Qwen3-8B} \\
\cmidrule(lr){3-9}\cmidrule(lr){10-16}
Drafter & Retrieval & MT & Trans. & Sum. & QA & Math & RAG & All & MT & Trans. & Sum. & QA & Math & RAG & All \\
\midrule
\multirow{5}{*}{None} & PLD & 1.42 & 1.30 & 1.46 & 1.27 & 1.48 & 1.36 & 1.40 & 1.21 & 1.01 & 1.27 & 1.12 & 1.38 & 1.23 & 1.23 \\
 & SuffixDecoding & 1.44 & 1.22 & 1.44 & 1.30 & 1.44 & 1.40 & 1.40 & 1.22 & 0.99 & 1.25 & 1.11 & 1.30 & 1.25 & 1.22 \\
 & RACER & 1.75 & \textbf{1.73} & 1.55 & 1.78 & \textbf{2.09} & 1.53 & 1.72 & 1.57 & \textbf{1.34} & 1.44 & \textbf{1.69} & \textbf{2.09} & 1.42 & 1.59 \\
 & SAM-Decoding & \textbf{1.82} & 1.67 & \textbf{1.64} & \textbf{1.87} & 2.05 & \textbf{1.64} & \textbf{1.79} & \textbf{1.58} & 1.18 & \textbf{1.50} & 1.60 & 1.97 & \textbf{1.51} & \textbf{1.60} \\
 & Token Recycling & 1.49 & 1.41 & 1.32 & 1.57 & 1.76 & 1.33 & 1.47 & 1.43 & 1.03 & 1.25 & 1.49 & 1.84 & 1.28 & 1.43 \\
\midrule
\multirow{4}{*}{EAGLE-3} & None (native) & 2.94 & 2.56 & 2.38 & 2.79 & 3.38 & 2.43 & 2.78 & 2.39 & \textbf{1.99} & 1.79 & 2.62 & \textbf{3.30} & 2.04 & 2.34 \\
 & PLD lookup & 2.42 & 2.36 & 1.96 & 2.64 & 2.36 & 2.03 & 2.30 & 2.02 & 1.90 & 1.65 & 2.29 & 2.29 & 1.81 & 1.99 \\
 & SAM lookup & 3.09 & 2.59 & 2.38 & \textbf{3.25} & 3.32 & 2.46 & 2.88 & 2.40 & 1.99 & 1.78 & \textbf{2.69} & 3.20 & 2.05 & 2.35 \\
 & \method{} & \textbf{3.32} & \textbf{2.66} & \textbf{2.63} & 3.15 & \textbf{3.57} & \textbf{2.67} & \textbf{3.08} & \textbf{2.50} & 1.98 & \textbf{1.88} & 2.66 & 3.28 & \textbf{2.18} & \textbf{2.44} \\
\midrule
\multirow{4}{*}{SpS} & None (native) & 1.40 & 1.16 & 1.20 & 1.22 & 1.63 & 1.25 & 1.33 & 0.86 & 0.85 & 0.78 & 0.71 & 1.15 & 0.82 & 0.86 \\
 & PLD lookup & \textbf{1.53} & \textbf{1.20} & \textbf{1.42} & \textbf{1.33} & \textbf{1.69} & \textbf{1.41} & \textbf{1.47} & \textbf{1.02} & \textbf{0.86} & \textbf{1.03} & \textbf{0.81} & \textbf{1.32} & \textbf{1.04} & \textbf{1.03} \\
 & SAM lookup & 1.47 & 1.16 & 1.22 & 1.31 & 1.67 & 1.29 & 1.38 & 0.89 & 0.85 & 0.79 & 0.74 & 1.18 & 0.85 & 0.88 \\
 & \method{} & 1.47 & 1.17 & 1.23 & 1.28 & 1.68 & 1.28 & 1.38 & 0.91 & 0.85 & 0.81 & 0.74 & 1.21 & 0.87 & 0.90 \\
\midrule
\multirow{4}{*}{SWIFT} & None (native) & 1.16 & 1.17 & 1.15 & 1.14 & 1.19 & 1.15 & 1.16 & 1.04 & 0.95 & 1.00 & 0.99 & 1.04 & 1.00 & 1.02 \\
 & PLD lookup & \textbf{1.52} & \textbf{1.37} & \textbf{1.54} & \textbf{1.37} & \textbf{1.54} & \textbf{1.46} & \textbf{1.49} & \textbf{1.28} & \textbf{1.02} & \textbf{1.30} & \textbf{1.14} & \textbf{1.34} & \textbf{1.27} & \textbf{1.27} \\
 & SAM lookup & 1.33 & 1.20 & 1.25 & 1.34 & 1.27 & 1.28 & 1.30 & 1.09 & 0.95 & 1.02 & 1.04 & 1.06 & 1.06 & 1.07 \\
 & \method{} & 1.36 & 1.21 & 1.31 & 1.32 & 1.32 & 1.33 & 1.33 & 1.11 & 0.96 & 1.04 & 1.04 & 1.07 & 1.07 & 1.08 \\
\midrule
\multirow{4}{*}{DFlash$^\dagger$} & None (native) & 3.13 & \textbf{2.71} & 2.66 & 2.58 & 3.36 & 2.70 & 2.93 & \textbf{2.68} & \textbf{2.19} & 1.97 & 2.07 & \textbf{4.85} & 2.33 & \textbf{2.58} \\
 & PLD lookup & 2.24 & 2.27 & 1.89 & 2.20 & 2.24 & 1.97 & 2.15 & 1.95 & 1.90 & 1.60 & 1.80 & 2.65 & 1.74 & 1.92 \\
 & SAM lookup & 3.10 & 2.69 & 2.60 & \textbf{2.65} & 3.24 & 2.65 & 2.90 & 2.63 & 2.18 & 1.94 & \textbf{2.08} & 4.65 & 2.28 & 2.54 \\
 & \method{} & \textbf{3.17} & 2.71 & \textbf{2.69} & 2.62 & \textbf{3.39} & \textbf{2.72} & \textbf{2.97} & 2.67 & 2.18 & \textbf{1.98} & 2.07 & 4.78 & \textbf{2.33} & 2.58 \\
\midrule
\multirow{4}{*}{CaDDTree$^\dagger$} & None (native) & 3.63 & \textbf{3.23} & 3.05 & 3.14 & \textbf{3.89} & 3.00 & 3.41 & \textbf{3.34} & \textbf{2.65} & \textbf{2.49} & 2.73 & \textbf{5.65} & \textbf{2.84} & \textbf{3.22} \\
 & PLD lookup & 2.46 & 2.62 & 2.02 & 2.54 & 2.42 & 2.09 & 2.35 & 2.24 & 2.39 & 1.77 & 2.22 & 2.91 & 1.93 & 2.20 \\
 & SAM lookup & 3.59 & 3.18 & 2.95 & \textbf{3.25} & 3.75 & 2.95 & 3.36 & 3.25 & 2.63 & 2.43 & \textbf{2.74} & 5.35 & 2.75 & 3.14 \\
 & \method{} & \textbf{3.65} & 3.19 & \textbf{3.06} & 3.18 & 3.87 & \textbf{3.00} & \textbf{3.42} & 3.31 & 2.63 & 2.47 & 2.72 & 5.55 & 2.81 & 3.19 \\
\bottomrule
\end{tabular}}
\caption{Spec-Bench: end-to-end speedup over AR by task category (multi-turn conversation, translation, summarization, question answering, mathematical reasoning, retrieval-augmented generation) and over all 560 turns. Drafter ``None'' runs each retrieval method standalone (Appendix~\ref{app:baselines}); host blocks follow Table~\ref{tab:main}; bold marks the best within each drafter block. $^\dagger$Official block-diffusion backend, timed against its own AR (Appendix~\ref{app:protocol}).}
\label{tab:specbench-cat}
\end{table*}

\begin{table*}[t]
\centering
\small
\fittable{%
\begin{tabular}{llrrrrrrr}
\toprule
Model & Host & All & MT & Trans. & Sum. & QA & Math & RAG \\
\midrule
Llama & EAGLE-3 & 1.106 & 1.127 & 1.040 & 1.106 & 1.129 & 1.056 & 1.100 \\
Llama & SpS & 1.036 & 1.049 & 1.004 & 1.019 & 1.048 & 1.030 & 1.027 \\
Llama & SWIFT & 1.147 & 1.171 & 1.037 & 1.141 & 1.158 & 1.115 & 1.153 \\
Llama & DFlash & 1.012 & 1.014 & 0.999 & 1.014 & 1.015 & 1.009 & 1.007 \\
Llama & CaDDTree & 1.002 & 1.006 & 0.989 & 1.001 & 1.012 & 0.993 & 1.000 \\
Qwen & EAGLE-3 & 1.041 & 1.048 & 0.994 & 1.050 & 1.014 & 0.996 & 1.069 \\
Qwen & SpS & 1.049 & 1.055 & 1.002 & 1.042 & 1.033 & 1.053 & 1.056 \\
Qwen & SWIFT & 1.055 & 1.064 & 1.005 & 1.048 & 1.042 & 1.035 & 1.068 \\
Qwen & DFlash$^\dagger$ & 0.999 & 0.998 & 0.995 & 1.008 & 0.999 & 0.986 & 1.003 \\
Qwen & CaDDTree$^\dagger$ & 0.990 & 0.990 & 0.993 & 0.991 & 0.999 & 0.982 & 0.989 \\
\bottomrule
\end{tabular}}
\caption{Spec-Bench speedup of the host with \method{} over the native host, by task group (multi-turn conversation, translation, summarization, question answering, mathematical reasoning, retrieval-augmented generation). Ratios of summed times within each group.}
\label{tab:specbench-groups}
\end{table*}

Table~\ref{tab:specbench-groups} breaks down the Spec-Bench speedup of \method{} over the native host into six task groups of 80 questions or conversations each, with all turns. Gains reach up to 1.171$\times$ on multi-turn conversation (Llama SWIFT), while low-reuse categories stay near parity across all hosts.

\section{Standalone Retrieval Baselines and Settings}
\label{app:baselines}
\begin{table*}[t]
\centering
\small
\setlength{\tabcolsep}{4pt}
\fittable{%
\begin{tabular}{llrrrrrrrrrr}
\toprule
& & \multicolumn{5}{c}{Model-free baselines} & \multicolumn{5}{c}{Host + \method{}} \\
\cmidrule(lr){3-7}\cmidrule(lr){8-12}
Model & Dataset & PLD & SuffixDec. & RACER & SAM-Dec. & TokenRec. & EAGLE-3 & SpS & SWIFT & DFlash$^\dagger$ & CaDDTree$^\dagger$ \\
\midrule
Llama & CanItEdit & 4.08 & 4.81 & 2.90 & \textbf{5.00} & 1.52 & 6.72 & 4.98 & 4.18 & 8.43 & 8.73 \\
Llama & HumanEvalFix & 2.50 & 2.83 & 2.45 & \textbf{3.30} & 1.61 & 5.52 & 2.96 & 2.72 & 5.66 & 6.25 \\
Llama & Spec-Bench & 1.40 & 1.40 & 1.72 & \textbf{1.79} & 1.47 & 3.08 & 1.38 & 1.33 & 2.97 & 3.42 \\
Qwen & CanItEdit & 4.09 & 4.92 & 3.01 & \textbf{5.32} & 1.60 & 6.21 & 4.37 & 3.92 & 10.44 & 10.86 \\
Qwen & HumanEvalFix$^\ast$ & 2.00 & 2.16 & 2.16 & \textbf{2.70} & 1.58 & 3.89 & 1.69 & 1.95 & 5.15 & 5.97 \\
Qwen & Spec-Bench & 1.23 & 1.22 & 1.59 & \textbf{1.60} & 1.43 & 2.44 & 0.90 & 1.08 & 2.58 & 3.19 \\
\bottomrule
\end{tabular}}
\caption{Speedup over AR ($\times$) of five standalone model-free retrieval baselines (current request only) alongside each host augmented with \method{}. Bold marks the fastest standalone retrieval method in every setting. Standalone baselines are relative to the AR of their shared batch, hosts to the AR of their own run (Appendix~\ref{app:protocol}). $^\dagger$Official block-diffusion backend, timed against its own AR. $^\ast$$\lambda{=}20$.}
\label{tab:modelfree}
\end{table*}

\begin{table*}[t]
\centering
\small
\begin{tabular}{p{0.15\textwidth}p{0.38\textwidth}p{0.38\textwidth}}
\toprule
Method & Our setting & Paper or official code \\
\midrule
\multicolumn{3}{l}{\emph{Standalone retrieval methods}} \\
PLD & match of the last 3 down to 1 tokens; continuation 10; a match with fewer than 10 following tokens is used and shortened & match width 3--1 and continuation 10; the official code skips such a match \\
SuffixDecoding & per-request suffix tree over prompt and output; tree speculation, depth 64, $\alpha{=}1$, minimum token probability 0.1 & global tree over earlier outputs plus per-request tree; our setting corresponds to its per-request-only ablation \\
SAM-Decoding & dynamic suffix automaton over prompt and output; match threshold 5; Token Recycling tree as auxiliary; chain 16 on code, 40 on Spec-Bench & also a static automaton built from a corpus; our setting corresponds to its ablation without the static automaton \\
Token Recycling & official 80-node template plus root, top-8 per token; adjacency matrix reset per request & matrix carried across requests \\
RACER & official automaton, capacity 10{,}000, $n$-gram 10, breadth 8; at most 60 nodes; automaton rebuilt per request & 64-node drafts; one automaton kept across questions \\
\midrule
\multicolumn{3}{l}{\emph{Hosts}} \\
SpS & fixed chain, Llama 9 and Qwen 5 tokens, the fastest native setting on development data & Spec-Bench's implementation: Hugging Face's adaptive chain-length heuristic with a 68M draft model \\
EAGLE-3 & 60 nodes, depth 5, top-10 & depth 5 in the official evaluation script; the paper and the official model loader use deeper trees \\
SWIFT & fixed layer set chosen offline among the upstream initialization and 24 random proposals (skip ratio 0.45); maximum draft length 25, stop threshold 0.8 & layer set optimized online during inference \\
DFlash & released drafters, block length 10 (Llama) and 16 (Qwen), 5 layers & same \\
CaDDTree & official planner; cost model profiled on our A100; at most 60 nodes (reached in at most 0.28\% of rounds) & node limit 1024; evaluated on Qwen3 only \\
\bottomrule
\end{tabular}
\caption{Settings of the baselines and hosts compared with their papers or official code. Like \method{}, all standalone retrieval methods use only the current request.}
\label{tab:baseline-settings}
\end{table*}

Table~\ref{tab:modelfree} reports all five standalone model-free retrieval baselines alongside the five \method{}-augmented hosts across all six model--dataset settings. Table~\ref{tab:baseline-settings} compares our settings of the standalone retrieval methods and hosts with their papers and official code. All standalone retrieval methods run on one shared backend with the same verification kernel and timing scope, on the same requests, and with proposals restricted to the current request. RACER proposes at most 60 nodes, while Token Recycling (and SAM-Decoding's auxiliary fallback) uses its official 80-node template plus the root.

\section{Implementation and Reproducibility}
\label{app:repro}
We will release the implementation of \method{}, including the host integrations, fixed default settings, and evaluation scripts, upon publication.

\end{document}